%% file: main.tex
\documentclass[10pt,twocolumn,letterpaper]{article}

\usepackage[pagenumbers]{cvpr} % To force page numbers, e.g. for an arXiv version

\input{preamble}
\makeatletter
\renewcommand\LenToUnit[1]{\dimexpr#1\relax\@gobble}
\makeatother
\usepackage{amsmath,amssymb,booktabs}
\usepackage[T1]{fontenc}
\usepackage[utf8]{inputenc}
\usepackage{graphicx}
\usepackage{fvextra}
\RecustomVerbatimEnvironment{verbatim}{Verbatim}{breaklines=true,fontsize=\footnotesize}
\usepackage{microtype}
\usepackage{xcolor}
\usepackage{multirow}
\newcommand{\negchange}[1]{\textcolor{green!50!black}{(-#1\%)}}

\usepackage[table]{xcolor}
\usepackage{booktabs}
\usepackage{multirow}
\usepackage{graphicx}
\usepackage{xcolor}
\usepackage{tabularx}
\providecommand{\negchange}[1]{%
  \textcolor{green!45!black}{(-#1\%)}%
}

\definecolor{cvprblue}{rgb}{0.21,0.49,0.74}
\usepackage[pagebackref,breaklinks,colorlinks,allcolors=cvprblue]{hyperref}

\def\confName{CVPR}
\def\confYear{2027}

\DeclareUnicodeCharacter{2014}{\textemdash}
\DeclareUnicodeCharacter{2013}{\textendash}
\DeclareUnicodeCharacter{00D7}{\ensuremath{\times}}

\title{Page First, Tokens Second: Hierarchical KV Compression for Long Visual Documents Understanding}

\author{
Tao Huang \quad Jun Ling \quad Yuan Sun \quad Junzhuo Liu \quad
Xuzheng Yang \quad Bowen Tang \quad
Peng Wang\thanks{Corresponding author.} \\[0.3em]
University of Electronic Science and Technology of China\\[0.2em]
{\tt\small taohuang0313@gmail.com}
}

\begin{document}
\maketitle
\input{sec/0_abstract}
\input{sec/intro_method}

\input{sec/experiments}
\input{sec/conclusion}
% \input{sec/LLM_usage_statement}

{
    \small
    \bibliographystyle{ieeenat_fullname}
    \bibliography{main}
}
\input{sec/X_suppl}


\end{document}

%% file: sec/0_abstract.tex
\begin{abstract}
Long visual documents incur substantial KV-cache memory and decoding costs, yet a question may depend on only a few pages and specific details within them. To exploit this question-dependent redundancy, we propose HieraDoc-KV, a training-free framework that organizes KV compression after full-document prefill into page-level budget allocation and within-page token selection. A shared question-conditioned relevance signal guides capped page budgets and identifies high-scoring tokens as anchors within each page. Anchor-conditioned log-determinant (ALD) completion fills the remaining quotas by selecting tokens for feature novelty relative to the anchors and previously selected tokens, potentially capturing complementary information. Evaluation on MMLongBench-Doc, LongDocURL, and SlideVQA shows consistent improvements over evaluated compression baselines. At 10\% initial total-KV retention, HieraDoc-KV improves accuracy over the strongest compressed baselines by 1.34–2.68 percentage points on the two PDF benchmarks. It also surpasses uncompressed FullKV in some settings and achieves a 2.65× decoding speedup in our 128K-context evaluation.
\end{abstract}

%% file: sec/intro_method.tex
\section{Introduction}
\label{sec:introduction}

Long visual documents impose substantial memory and decoding costs on vision-language models. Encoding many high-resolution pages produces a long sequence of visual tokens~\cite{qwen2vl,llavaov}, whose key and value states are cached and repeatedly accessed during autoregressive answer generation~\cite{hdkv_kwon2023pagedattention,tgvkv}. In our experiments with Qwen3-VL-8B~\cite{qwen3vl}, the uncompressed KV cache occupies 17.96~GiB at 128K context before answer generation (Table~\ref{tab:efficiency}). Reducing this storage and access burden requires selecting which cached information to retain while maintaining answer quality.

\begin{figure*}[t]
    \centering
    \includegraphics[width=\textwidth]{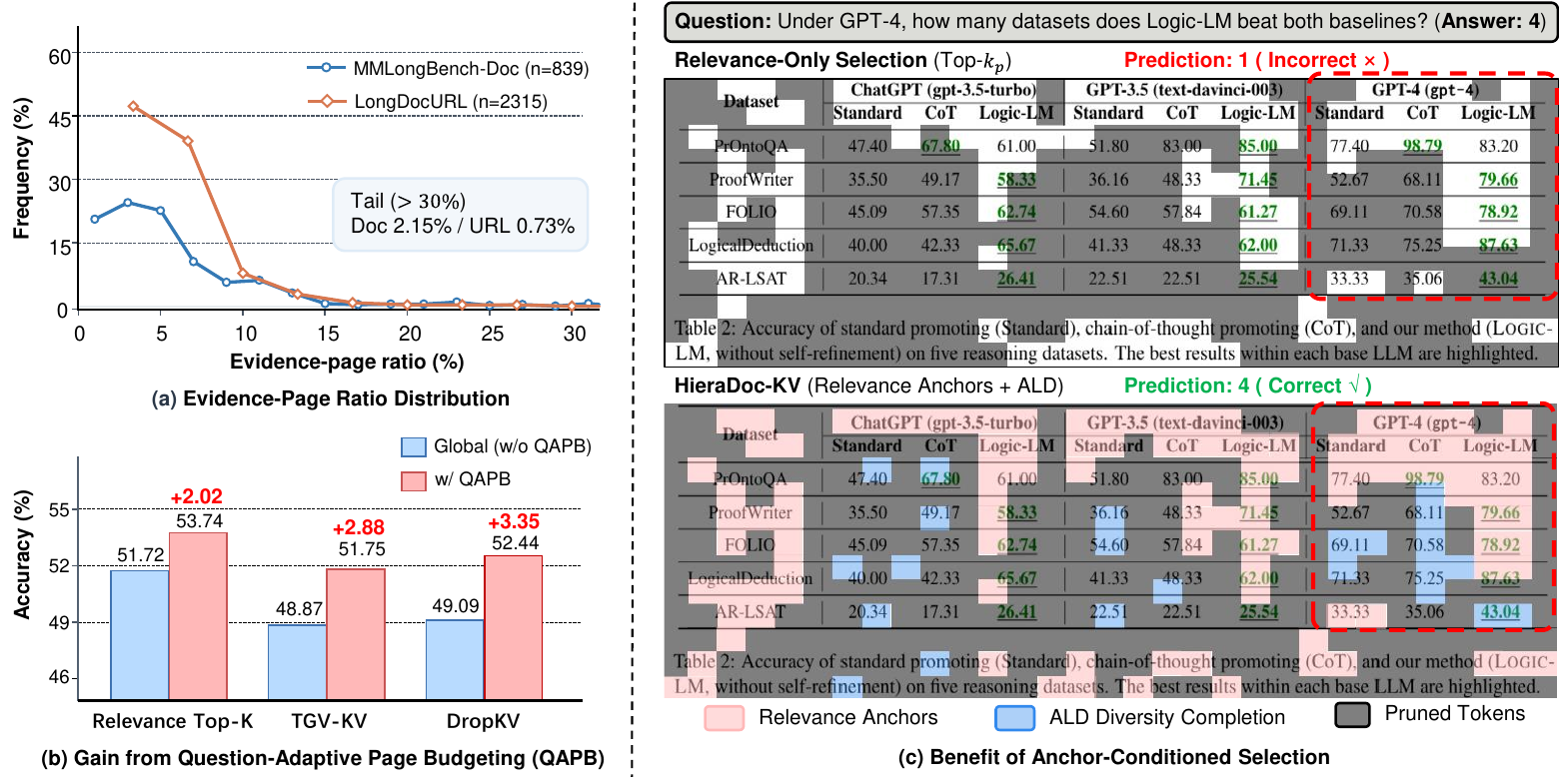}
\caption{
    \textbf{Motivation for hierarchical KV cache compression in long visual documents.}
    \textbf{(a) Evidence-page sparsity:}
    Distribution of the fraction of input pages annotated as evidence among answerable questions with evidence annotations.
    \textbf{(b) Benefit of page budgeting:}
    Under a matched 10\% initial total-KV budget, question-adaptive page budgeting (QAPB) improves Relevance Top-$K$, TGV-KV, and DropKV on MMLongBench-Doc with Qwen3-VL-8B.
    Red labels indicate accuracy gains in percentage points.
    \textbf{(c) Benefit of anchor-conditioned selection:}
    Under the same page quota, HieraDoc-KV (\emph{bottom}) combines relevance anchors (pink) with anchor-conditioned ALD completion (blue) to retain comparison entries omitted by relevance-only selection (\emph{top}), producing the correct answer in this case.
}
    \label{fig:motivation}
\end{figure*}

Such compression can exploit question-dependent redundancy: information useful to the document as a whole may not be needed for a particular answer. Among answerable questions with evidence-page annotations, the median fractions of input pages annotated as evidence are only 4.4\% on MMLongBench-Doc~\cite{mmlongdoc} and 6.7\% on LongDocURL~\cite{longdocurl} (Figure~\ref{fig:motivation}(a)). A reader answering a question may similarly locate promising pages, identify directly relevant cues, and inspect additional context needed to interpret or compare them. For example, judging whether a method outperforms alternatives requires both its results and the corresponding baseline results. This selective use of document content provides an intuitive analogy for question-guided token selection, organized from pages to information within each page.

Existing cache compression and visual token reduction methods select tokens using importance~\cite{snapkv,bacon}, diversity~\cite{divprune}, or combinations of these criteria~\cite{mixkv,cdpruner}. When selection operates globally over a flattened document sequence, tokens from different pages compete for a shared budget without explicit page-level allocation. Retaining many high-scoring tokens may consequently omit other supporting information needed across pages. Figure~\ref{fig:motivation}(b) provides empirical support for explicit page allocation: under matched KV budgets, introducing question-adaptive page quotas improves Relevance Top-$K$, TGV-KV~\cite{tgvkv}, and DropKV~\cite{dropkv} by 2.02, 2.88, and 3.35 accuracy points, respectively. The Top-$K$ comparison holds relevance scores fixed, while the additional comparisons demonstrate that the benefit extends to different token-selection criteria.

Within a supporting page, relevance-only selection can repeatedly capture cues that directly match the question while omitting associated context or comparison entries. Selecting diverse tokens independently of those cues can broaden coverage, but may still duplicate information already represented by them. Conditioning additional selection on retained cues offers an opportunity to explore potentially complementary information. Figure~\ref{fig:motivation}(c) illustrates one such case: under the same page quota, anchor-conditioned selection retains comparison entries omitted by relevance-only selection. This motivates coordinating page-level capacity allocation with within-page selection that accounts for what has already been retained.

We propose HieraDoc-KV, a training-free framework that connects these decisions through a shared question-conditioned relevance signal. Question-Adaptive Page Budgeting converts page priorities into integer quotas under a fixed total cache budget, redistributing capacity when a page reaches its retention cap. Within each quota, tokens with high relevance scores establish an anchor set. Anchor-Conditioned Log-Determinant (ALD) completion then greedily selects additional tokens according to their feature novelty relative to the anchors and previously selected tokens. These additional tokens may provide supporting information beyond that represented by the anchors. The shared relevance signal links page allocation and anchoring, while the page quotas constrain within-page completion. After full-document prefill, the same selected positions are retained across decoder layers and heads, yielding a compact cache with the original positional coordinates preserved.

We evaluate HieraDoc-KV on MMLongBench-Doc, LongDocURL, and SlideVQA~\cite{slidevqa} using Qwen3-VL-8B-Instruct and GLM-4.6V-Flash~\cite{glm4v}, with additional Qwen3-VL-4B-Instruct results in the supplement. At 10\% initial total-KV retention, HieraDoc-KV achieves the highest answer quality among the evaluated compression methods across all three benchmarks. On MMLongBench-Doc and LongDocURL, it improves accuracy over the strongest compressed baselines by 1.34--2.68 percentage points. It also exceeds FullKV in some evaluated settings: on LongDocURL, Qwen3-VL-8B achieves 62.41\% accuracy with HieraDoc-KV, compared with 60.36\% using the full cache. These results demonstrate that substantial cache reduction can preserve, and sometimes improve, measured answer accuracy. At 128K context, HieraDoc-KV reduces initial KV memory by 90\%, achieves a $2.65\times$ decoding speedup, and reduces end-to-end runtime by 13.6\% relative to the FlashAttention-2~\cite{flashattention2} FullKV baseline.

Our contributions are threefold:
\begin{itemize}
    \item We formulate document KV compression as question-guided selective retention through coupled page-level budget allocation and within-page token selection.

    \item We introduce HieraDoc-KV, which links question-adaptive page quotas with anchor-conditioned feature selection through a shared relevance signal.

    \item We demonstrate consistent answer-quality gains over evaluated compression baselines, including improvements over FullKV in some settings, and examine the design through controlled ablations, evidence-page analysis, and runtime measurements.
\end{itemize}

\section{Related Work}
\label{sec:related_work}

\noindent\textbf{Long Document Understanding.}
Long visual document understanding requires locating sparse
evidence and integrating heterogeneous content across
pages~\cite{mmlongdoc,longdocurl,slidevqa}.
One line of work studies how to access and ground evidence
in long documents. ColPali~\cite{colpali} learns visual page representations for retrieval, while VisRAG~\cite{yu2025visrag} and M3DocRAG~\cite{m3docrag} retrieves page images before
answering, Doc-$V^*$~\cite{docvstar} starts from a thumbnail
overview and fetches pages as reasoning progresses, and
DocSeeker~\cite{docseeker} incorporates evidence localization into
a learned reasoning workflow.
Beyond page access, another direction focuses on how to present
and compress document content for inference. Hi-VT5~\cite{hdkv_tito2023mpdocvqa} learns hierarchical page summaries for multipage question answering.
LoC~\cite{hdkv_jo2026loudclear} improves the readability of
retrieved pages through resolution scaling and region-level OCR,
while DocPrune~\cite{docprune} progressively prunes document
tokens according to question relevance and model comprehension.
Closer to cache-level optimization, LMDocRag~\cite{lmdocrag}
retrieves regions with precomputed, layout-compressed visual
features and applies modality-specific KV cache compression
during generation.
HieraDoc-KV instead focuses on what visual evidence to retain for
decoding after the answering model has processed the full document
during prefill.

\noindent\textbf{KV Cache and Visual Token Compression.}
KV cache compression reduces generation costs through token
scoring, budget allocation, and redundancy control.
H2O retains recent tokens and attention heavy
hitters~\cite{h2o}, while Scissorhands exploits persistent
token importance~\cite{scissorhands}.
SnapKV uses observation-window attention~\cite{snapkv},
and BACON calibrates it with last-query evidence~\cite{bacon};
TGV-KV uses textual guidance~\cite{tgvkv}, whereas DropKV
scores eviction impact through residual-output
perturbation~\cite{dropkv}.
Attention sinks show that high attention need not indicate
semantic importance~\cite{streamingllm}.
For allocation, AdaKV adapts head budgets~\cite{adakv},
while PyramidKV~\cite{pyramidkv}, VL-Cache~\cite{vlcache},
and MEDA~\cite{meda} allocate capacity across layers.
Related visual token reduction operates before or during
prefill: VisionZip compresses encoder outputs~\cite{visionzip},
while FastV~\cite{fastv} and SparseVLM~\cite{sparsevlm}
prune tokens within the language model.
AVTP adapts retention across images~\cite{avtp},
and STAR-Pro refines subsets across
stages~\cite{starpro}.
To reduce redundancy, DivPrune emphasizes
diversity~\cite{divprune}, MixKV combines importance and
diversity at the head level~\cite{mixkv},
CDPruner incorporates instruction relevance into a
determinantal objective~\cite{cdpruner},
and CoIn balances informativeness with feature-space
coverage~\cite{coin}.
HieraDoc-KV focuses on coordinating question-adaptive page
budgeting with anchor-conditioned within-page selection
under a fixed visual KV budget after full-document prefill.

\section{Method}
\label{method}

\begin{figure*}[t]
    \centering
    \includegraphics[width=\textwidth]{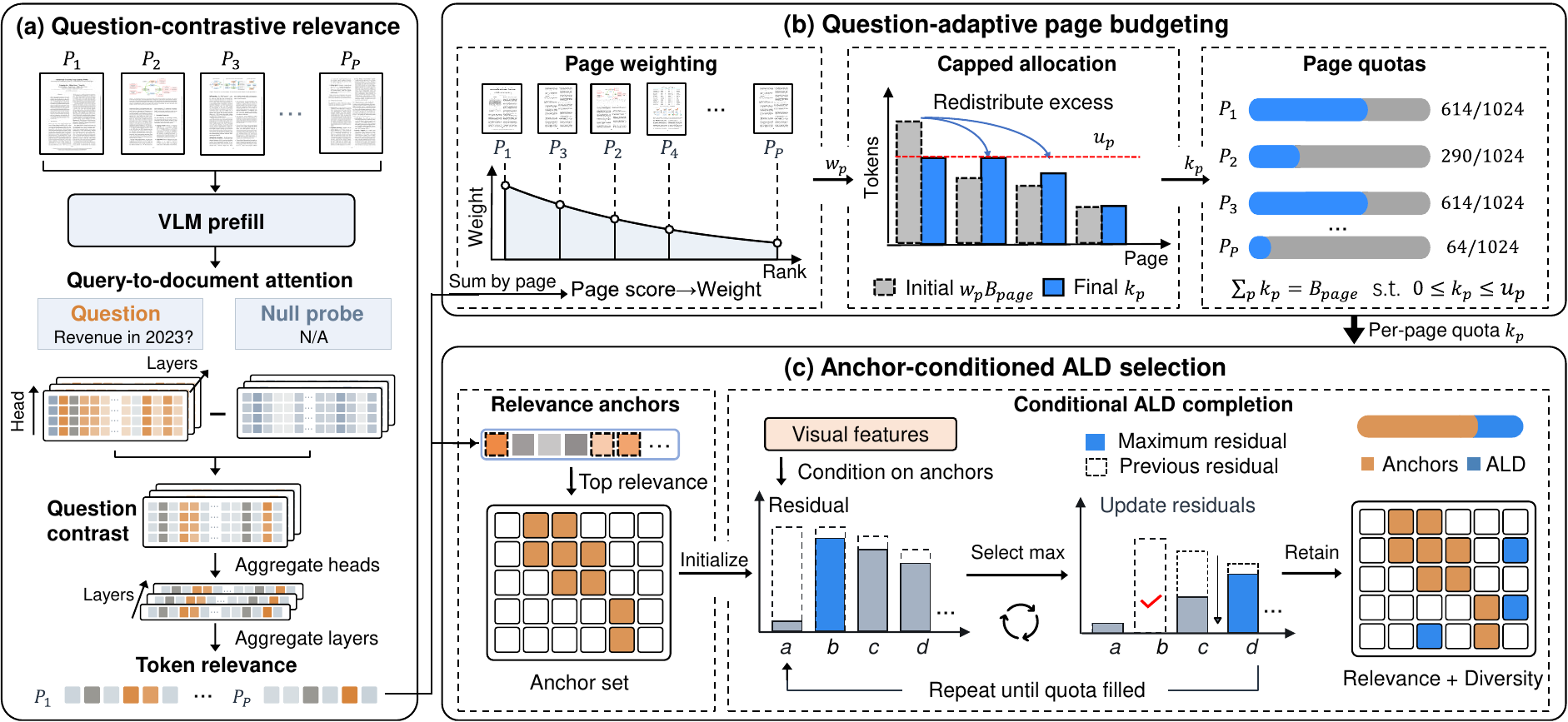}
    \caption{
        Overview of HieraDoc-KV.
        Question-contrastive relevance connects two stages of
        hierarchical visual information retention.
        \textbf{Cross-page allocation:}
        page scores are converted into rank-based weights,
        and capped budget allocation produces question-adaptive
        page quotas.
        \textbf{Within-page selection:}
        highly relevant positions serve as anchors, followed by
        conditional ALD completion that updates candidate novelty
        as the retained set grows.
        The resulting visual positions are shared across decoder
        layers and KV heads to construct a compact cache.
    }
    \label{fig:framework}
\end{figure*}

\subsection{Overview and Budget Formulation}
\label{overview-and-budget-formulation}

HieraDoc-KV exploits the native page structure of long visual
documents to connect question-adaptive resource allocation
with complementary visual selection.
As illustrated in Figure~\ref{fig:framework}, a shared
question-contrastive relevance signal guides two coupled stages:
\textbf{cross-page budget allocation}, which determines how much
visual information each page can retain, and
\textbf{within-page visual selection}, which determines which
positions occupy that capacity.
Across pages, relevance-based priorities and retention caps
regulate the distribution of a fixed visual budget.
Within each page, relevance anchors establish the initial
retained set, and anchor-conditioned selection incrementally
adds complementary visual features.
Page quotas link the two stages: allocation adapts to the
current question, while conditional selection adapts to the
content already retained.
The selected visual positions are combined with all
nonvisual positions to construct a shared-position KV cache
after full-context prefill.

Formally, consider an input context of $N$ total token positions,
consisting of $P$ document pages $\{\mathcal V_p\}_{p=1}^{P}$—where
$\mathcal V_p$ denotes all token positions of page $p$ as a unified
set—and the question prompt positions $\mathcal Q$, such that
$N=|\mathcal Q|+\sum_{p=1}^{P}|\mathcal V_p|$.
Given a target initial total-KV retention ratio $\rho\in(0,1)$
($\rho=0.1$ by default), we keep $\mathcal Q$ intact to preserve
instruction semantics and allocate the remaining page budget
$B_{\mathrm{page}}$ across the $P$ pages:
\begin{equation}
    \label{eq:method_budget}
    B=\lfloor\rho N\rfloor,
    \qquad
    B_{\mathrm{page}}=B-|\mathcal Q|.
\end{equation}
Cross-page allocation partitions $B_{\mathrm{page}}$ into integer
page quotas $\{k_p\}_{p=1}^{P}$ satisfying
$\sum_{p=1}^{P}k_p=B_{\mathrm{page}}$.
Within-page selection then constructs a retained token subset
$\widehat{\mathcal V}_p\subseteq\mathcal V_p$ with
$|\widehat{\mathcal V}_p|=k_p$ for each page $p$.

\hypertarget{question-contrastive-relevance}{%
\subsection{Question-Contrastive Relevance}\label{question-contrastive-relevance}}
Content-free inputs have been used to calibrate language-model
predictions~\cite{calibrate}. To mitigate question-independent biases in query-to-document attention, we adopt attention-based query
calibration~\cite{hdkv_chen2025icr}. We compare attention
from the actual question \(x=Q\) with attention from a null
probe \(x=\varnothing\), obtained by replacing the question
with \texttt{N/A} in the same prompt slot. Both probes share
the cached multimodal document prefix.

Let \(\mathcal Q_x\) denote the query token positions corresponding to probe \(x\). For decoder layer \(\ell\), query head \(h\), and document position \(i\), the query-averaged attention weight is
\begin{equation}
\label{eq:method_question_attention}
\begin{aligned}
a^x_{\ell h t i}
&=\operatorname{softmax}_{j\leq t}
\!\left(\frac{\langle q^x_{\ell h t},k^x_{\ell,g(h),j}\rangle}{\sqrt{d_h}}\right)_{\!i},\\
\bar a^x_{\ell h i}
&=\frac{1}{|\mathcal Q_x|}\sum_{t\in\mathcal Q_x}a^x_{\ell h t i},
\end{aligned}
\end{equation}
where $g(h)$ maps query head $h$ to its shared KV head
under grouped-query attention~\cite{gqa}, and $d_h$ is
the head dimension. Queries and keys retain the model's native normalization and positional encodings over the complete causal context. The null probe is evaluated with an additional text-only pass over the cached document prefix.

We compute the token-level relevance score \(s_i\) by summing the
difference between the actual-question and null-probe attention
readouts over all layers and heads. We then sum these scores over
all token positions of each page \(\mathcal V_p\) to obtain the
page-level relevance score \(S_p\):
\begin{equation}
\label{eq:method_contrast}
s_i=\sum_{\ell,h}(\bar a^Q_{\ell h i}-\bar a^{\varnothing}_{\ell h i}),
\qquad
S_p=\sum_{i\in\mathcal V_p}s_i.
\end{equation}
A single calibrated signal provides both macro-level
query affinity \(S_p\) for cross-page budgeting and fine-grained
token relevance \(s_i\) (\(i \in \mathcal V_p\)) for within-page
anchoring.

\hypertarget{question-adaptive-page-budgeting}{%
\subsection{Question-Adaptive Page Budgeting}\label{question-adaptive-page-budgeting}}

Contrastive page scores \(S_p\) can be negative and may
vary in scale across document--question pairs. We therefore
derive page priorities from the relative order of these
scores. Sorting the scores in descending order, with ties
broken by document order, assigns each page a zero-based
rank \(r_p\in\{0,\ldots,P-1\}\). We compute the allocation
weights as
\begin{equation}
\label{eq:method_page_weights}
w_p=
\frac{\exp[-r_p/(\max(1,P-1)T)]}
{\sum_{j=1}^{P}\exp[-r_j/(\max(1,P-1)T)]}.
\end{equation}
The normalization \(r_p/\max(1,P-1)\) places ranks in
\([0,1]\) for any \(P\ge 1\). The temperature \(T>0\)
controls how sharply the weights decay with rank and
defaults to \(0.15\).

To prevent a single high-scoring page from monopolizing the entire cache budget and to preserve multi-page reasoning capacity, we impose a per-page retention cap \(u_p=\lfloor c |\mathcal V_p|\rfloor\) with maximum retention ratio \(c \in (0, 1]\) (default \(c=0.6\)). The integer quotas must satisfy
\begin{equation}
\label{eq:method_page_quotas}
\sum_{p=1}^{P}k_p=B_{\mathrm{page}},\qquad 0\leq k_p\leq u_p,\qquad k_p\in\mathbb Z.
\end{equation}
For any feasible page budget $0\leq B_{\mathrm{page}}\leq\sum_p u_p$, we construct the quotas via iterative capped water-filling. Starting from \(k_p=0\), each round distributes the remaining unallocated budget proportionally to \(w_p\) across unsaturated pages (\(k_p < u_p\)), flooring and clipping increments to available capacity \(u_p - k_p\). Saturated pages redirect excess budget to remaining pages in subsequent rounds; once all proposed increments fall below one, residual tokens are assigned by largest fractional shares with deterministic tie-breaking.

\hypertarget{anchor-conditioned-visual-selection}{%
\subsection{Anchor-Conditioned Within-Page Selection}\label{anchor-conditioned-visual-selection}}

While page budgets determine \emph{where} capacity is spent,
within-page selection must balance question relevance with
complementary information coverage.
Relevance-only selection can concentrate on question-matching
cues, such as table headers and category names, while overlooking
associated values and other answer-bearing details.
Conversely, feature diversity alone does not explicitly
prioritize question relevance within a page.
We therefore first retain question-relevant anchors and
then select complementary page tokens conditioned on
these anchors to complete each page's quota.

Given page quota $k_p$, we first retain the top $m_p$
most relevant token positions in $\mathcal V_p$ as relevance
anchors $A_p$:
\begin{equation}
\label{eq:method_anchors}
m_p=\lfloor\alpha k_p\rfloor,\qquad
A_p=\operatorname{Top}_{m_p}(\mathcal V_p; s),
\end{equation}
where $\alpha\in[0,1]$ controls the anchor fraction
(default $\alpha=0.75$).
The remaining $k_p-m_p$ positions are selected conditionally
on the features already represented by $A_p$.

For each token position $i\in\mathcal V_p$, let
$x_{p,i}\in\mathbb R^d$ denote its feature representation
from the vision backbone.
We preserve their native magnitudes and stack them into
$X_p\in\mathbb R^{|\mathcal V_p|\times d}$ to construct a
trace-scaled regularized Gram matrix:
\begin{equation}
\label{eq:method_gram}
G_p=X_pX_p^\top+\lambda_p I,\qquad
\lambda_p=\kappa
\frac{\operatorname{tr}(X_pX_p^\top)}{|\mathcal V_p|},
\end{equation}
where $\kappa=10^{-3}$ sets the regularization strength
relative to the mean squared feature norm.

The Anchor-Conditioned Log-Determinant (ALD) selector completes the page subset by approximately
maximizing the conditional feature volume \citep{dpp}:
\begin{equation}
\label{eq:method_conditional_selection}
\max_{\substack{
C_p\subseteq\mathcal V_p\setminus A_p\\
|C_p|=k_p-m_p
}}
\log\det G_p[A_p\cup C_p,A_p\cup C_p].
\end{equation}
Conditioning on $A_p$ favors page features that are
underrepresented in the anchor set.
For any active subset $S\subseteq\mathcal V_p$, the marginal
log-determinant gain of adding candidate
$i\in\mathcal V_p\setminus S$ is governed by the
Schur complement:
\begin{equation}
\label{eq:method_marginal_gain}
\begin{aligned}
\Delta(i\mid S)
&=\log\delta_i(S),\\
\delta_i(S)
&=G_{p,ii}
-G_{p,iS}G_{p,SS}^{-1}G_{p,Si}.
\end{aligned}
\end{equation}
$\delta_i(S)$ measures regularized feature novelty
conditioned on the positions in $S$.
Starting from $S=A_p$, we repeatedly append the candidate
$i^*=\arg\max_{i\in\mathcal V_p\setminus S}\delta_i(S)$ via
$S\leftarrow S\cup\{i^*\}$ until $|S|=k_p$, yielding the
completed page subset $\widehat{\mathcal V}_p=S=A_p\cup C_p$
with completion tokens $C_p=S\setminus A_p$.

To evaluate conditional gains efficiently, we maintain
the residuals incrementally through Cholesky projection
updates~\cite{hdkv_chen2018fastdpp}.
Denoting $c_{ti}$ as the projection coefficient at step $t$,
pivot $j_t$ updates all remaining candidates via
\begin{equation}
\label{eq:method_residual_update}
\begin{aligned}
c_{ti}
&=
\frac{
G_{p,j_t i}-\sum_{v<t}c_{v j_t}c_{vi}
}{
\sqrt{\delta_{j_t}}
},\\
\delta_i
&\leftarrow\delta_i-c_{ti}^{2}.
\end{aligned}
\end{equation}
We initialize $\delta_i=G_{p,ii}$ and first process all
forced anchors in their original token order through
Eq.~\eqref{eq:method_residual_update}.
This conditions the residuals on the complete anchor set,
after which we greedily select the $k_p-m_p$ free pivots.
The incremental procedure requires $O(|\mathcal V_p|^2d)$ for Gram
construction and $O(k_p^2|\mathcal V_p|)$ for residual updates
per active page ($k_p>0$).

\subsection{Shared-Position KV Cache Construction}

We combine the preserved prompt positions with the selected token positions across all pages to form the unified retention set:
\begin{equation}
\mathcal S=\mathcal Q\cup\bigcup_{p=1}^{P}\widehat{\mathcal V}_p,
\qquad |\mathcal S|=B.
\end{equation}
We apply this shared position set across all $L$ decoder
layers and $H_{\mathrm{kv}}$ native KV heads. Each layer and head independently gathers its K/V states at the retained indices in their original sequence order, preserving the original positional coordinates. This shared selection avoids repeated token selection across layers and heads.

For a model with $L$ layers, $H_{\mathrm{kv}}$ KV heads,
head dimension $d_h$, and $b$ bytes per element, the
retained document KV cache size before answer decoding is:
\begin{equation}
\label{eq:method_kv_memory}
\mathcal M_{\mathrm{KV}}
=2LH_{\mathrm{kv}}d_hbB,
\qquad
\frac{\mathcal M_{\mathrm{KV}}}
{\mathcal M_{\mathrm{full}}}
=\frac{B}{N}.
\end{equation}
Newly generated tokens are appended normally during
autoregressive decoding.

%% file: sec/experiments.tex
\section{Experiments}
\label{sec:experiments}

\subsection{Main Results}
\label{sec:main_results}

\begin{table*}[t]
\centering
\small
\setlength{\tabcolsep}{2.5pt}
\renewcommand{\arraystretch}{0.95}
\caption{
Document QA accuracy (\%) on MMLongBench-Doc and
LongDocURL with Qwen3-VL-8B-Instruct and GLM-4.6V-Flash.
Budgets denote nominal initial total-KV retention ratios.
Bold indicates the best compressed result within each
model--budget group.
FullKV is the uncompressed reference.
}
\label{tab:main_results}
\begin{tabularx}{\textwidth}{
  l|c|
  *{7}{>{\centering\arraybackslash}X}|
  *{5}{>{\centering\arraybackslash}X}
}
\toprule
\multirow{2}{*}{Method} & \multirow{2}{*}{Budget} & \multicolumn{7}{c}{\textbf{MMLongBench-Doc}} & \multicolumn{5}{c}{\textbf{LongDocURL}} \\
\cmidrule(lr){3-9}
\cmidrule(lr){10-14}
 &  & TXT & LAY & CHA & TAB & FIG & UNA & \textbf{Avg.} & FIG & LAY & TAB & TXT & \textbf{Avg.} \\
\midrule
\multicolumn{14}{c}{\textit{\textbf{Qwen3-VL-8B-Instruct}}} \\
\midrule
FullKV & 100\% & 54.13 & 50.65 & 49.37 & 53.29 & 48.82 & 64.57 & 54.92 & 60.54 & 47.16 & 59.43 & 64.14 & 60.36 \\
\midrule
AdaKV~\cite{adakv} & \multirow{6}{*}{5\%} & \textbf{45.94} & 46.68 & 42.27 & 48.15 & 42.22 & 61.43 & 48.78 & 58.44 & 47.79 & \textbf{56.77} & 63.69 & 58.83 \\
MixKV~\cite{mixkv} &  & 45.75 & 42.73 & 43.19 & \textbf{50.16} & 42.48 & 62.78 & 49.75 & 59.95 & 48.06 & 56.52 & 64.14 & 59.14 \\
BACON~\cite{bacon} &  & 43.65 & 42.42 & 38.65 & 44.19 & 41.61 & 59.19 & 47.12 & 58.05 & 45.51 & 55.74 & 61.44 & 57.32 \\
TGV-KV~\cite{tgvkv} &  & 45.93 & 46.85 & 39.47 & 44.35 & \textbf{46.18} & 58.74 & 48.27 & 57.16 & 43.92 & 55.11 & 59.69 & 55.88 \\
DropKV~\cite{dropkv} &  & 44.37 & 42.70 & 42.97 & 45.18 & 39.69 & 56.05 & 46.88 & 59.47 & 46.82 & 55.46 & 62.60 & 58.14 \\
\rowcolor{gray!20}
\textbf{HieraDoc-KV (Ours)} &  & 44.72 & \textbf{49.46} & \textbf{44.90} & 48.79 & 43.15 & \textbf{64.13} & \textbf{50.17} & \textbf{59.99} & \textbf{54.06} & 56.67 & \textbf{67.29} & \textbf{60.52} \\
\midrule
AdaKV~\cite{adakv} & \multirow{6}{*}{10\%} & 48.51 & 43.69 & 44.87 & 48.65 & 44.76 & 63.68 & 51.07 & 61.07 & 48.66 & 57.51 & 63.89 & 59.80 \\
MixKV~\cite{mixkv} &  & 48.48 & 48.48 & 47.68 & 51.42 & 46.09 & 64.13 & 52.49 & 60.79 & 47.11 & 56.68 & 64.56 & 59.59 \\
BACON~\cite{bacon} &  & 45.62 & 46.01 & 39.82 & 49.44 & 43.72 & 63.23 & 49.77 & 61.11 & 48.30 & 56.94 & 64.31 & 59.40 \\
TGV-KV~\cite{tgvkv} &  & 45.03 & 43.30 & 40.85 & 45.95 & 44.17 & 61.88 & 48.87 & 60.53 & 45.28 & 56.93 & 62.79 & 58.44 \\
DropKV~\cite{dropkv} &  & 45.31 & 48.58 & 39.82 & 49.03 & 45.47 & 57.85 & 49.09 & 61.29 & 47.90 & 57.43 & 64.68 & 59.89 \\
\rowcolor{gray!20}
\textbf{HieraDoc-KV (Ours)} &  & \textbf{52.27} & \textbf{50.88} & \textbf{48.03} & \textbf{54.86} & \textbf{48.82} & \textbf{64.57} & \textbf{55.17} & \textbf{62.13} & \textbf{55.89} & \textbf{57.57} & \textbf{70.29} & \textbf{62.41} \\
\midrule
\multicolumn{14}{c}{\textit{\textbf{GLM-4.6V-Flash}}} \\
\midrule
FullKV & 100\% & 41.64 & 44.54 & 36.36 & 41.18 & 40.73 & 58.74 & 46.14 & 61.18 & 56.36 & 56.84 & 68.12 & 61.51 \\
\midrule
AdaKV~\cite{adakv} & \multirow{6}{*}{5\%} & 38.50 & 40.61 & 33.55 & 37.96 & 38.29 & 59.19 & 43.28 & 57.64 & 52.36 & 53.46 & 65.73 & 58.26 \\
MixKV~\cite{mixkv} &  & 37.04 & 37.46 & 35.24 & 37.57 & 37.81 & 59.64 & 43.15 & 55.58 & 48.99 & 53.43 & 65.04 & 57.01 \\
BACON~\cite{bacon} &  & 37.38 & 38.91 & 35.71 & 34.33 & 37.48 & 58.30 & 42.48 & 54.19 & 51.76 & 51.34 & 63.77 & 56.16 \\
TGV-KV~\cite{tgvkv} &  & 36.69 & 40.81 & 35.24 & 32.72 & \textbf{39.78} & 56.05 & 41.75 & 54.51 & 52.71 & 50.31 & 63.25 & 55.81 \\
DropKV~\cite{dropkv} &  & 32.36 & 30.79 & 29.65 & 27.13 & 36.34 & 58.30 & 38.43 & 48.84 & 45.24 & 42.36 & 58.53 & 49.62 \\
\rowcolor{gray!20}
\textbf{HieraDoc-KV (Ours)} &  & \textbf{39.58} & \textbf{41.18} & \textbf{40.85} & \textbf{38.58} & 39.23 & \textbf{61.44} & \textbf{45.38} & \textbf{58.97} & \textbf{53.95} & \textbf{55.47} & \textbf{66.00} & \textbf{59.83} \\
\midrule
AdaKV~\cite{adakv} & \multirow{6}{*}{10\%} & 38.84 & 42.87 & 38.42 & 38.91 & 40.17 & \textbf{60.34} & 45.42 & 59.75 & 54.31 & 53.78 & 66.90 & 59.55 \\
MixKV~\cite{mixkv} &  & 38.51 & 40.42 & 37.49 & 38.04 & 38.90 & 60.09 & 44.31 & 57.75 & 52.37 & 53.98 & 66.39 & 58.58 \\
BACON~\cite{bacon} &  & 39.47 & \textbf{43.80} & 38.05 & 39.58 & 41.60 & 58.74 & 45.12 & 59.36 & 55.36 & 54.03 & 66.52 & 59.35 \\
TGV-KV~\cite{tgvkv} &  & 39.04 & 41.41 & 38.61 & 36.87 & 41.78 & 57.85 & 44.85 & 58.40 & 55.32 & 53.37 & 65.32 & 58.73 \\
DropKV~\cite{dropkv} &  & 35.84 & 35.33 & 34.66 & 29.53 & 37.02 & 55.16 & 40.25 & 54.63 & 48.25 & 46.43 & 61.98 & 53.47 \\
\rowcolor{gray!20}
\textbf{HieraDoc-KV (Ours)} &  & \textbf{39.71} & 42.74 & \textbf{43.38} & \textbf{39.98} & \textbf{42.25} & 59.64 & \textbf{46.76} & \textbf{59.86} & \textbf{55.67} & \textbf{55.91} & \textbf{68.40} & \textbf{61.07} \\
\bottomrule
\end{tabularx}
\end{table*}

We evaluate HieraDoc-KV on three long visual document
benchmarks, focusing on answer quality across model architectures,
inference efficiency under limited KV budgets, and the
contributions of cross-page allocation and within-page
selection.

\subsection{Experimental Setup}
\label{sec:experimental_setup}

\noindent\textbf{Benchmarks.}
We conduct our main evaluation on fixed dataset snapshots containing all 1,082 questions from MMLongBench-Doc~\cite{mmlongdoc} and all 2,325 questions from LongDocURL~\cite{longdocurl}. MMLongBench-Doc uses complete visually rich PDF documents averaging 47.5 pages. LongDocURL covers document understanding, numerical reasoning, and cross-element localization, for which we use the official 30-page input lists. We additionally evaluate on SlideVQA~\cite{slidevqa} using 20 slides per input to assess applicability to presentation documents.

\noindent\textbf{Evaluation protocol.}
We use the official dataset-specific scoring functions, reporting ACC and F1 on MMLongBench-Doc, ACC on LongDocURL, and answer F1 on SlideVQA. For Qwen3-VL, non-list answers are parsed from final-answer tags, while list answers are extracted using GPT-5.1 from the question and model response alone. For GLM, native answer wrappers are normalized before scoring. All compared methods within each backbone share the same evaluation protocol, and failed cases remain in the evaluation denominator. Dataset and evaluator revisions, extraction settings, and complete prompts are provided in the appendix.

\noindent\textbf{Models.}
We use Qwen3-VL-8B-Instruct and
GLM-4.6V-Flash, with additional
Qwen3-VL-4B-Instruct results in the supplement.
All methods use the same visual inputs, prompts, answer-extraction
pipeline, and greedy decoding with at most 1,024 generated tokens.
We retain native image preprocessing with a limit of 2,048 visual tokens per page.

\noindent\textbf{Comparisons.}
We compare against the uncompressed FullKV reference
and AdaKV~\cite{adakv}, MixKV~\cite{mixkv},
BACON~\cite{bacon}, TGV-KV~\cite{tgvkv},
and DropKV~\cite{dropkv}.
We use the released baseline implementations, adopting
the AdaKV-based versions of MixKV and BACON.
Retention ratios are defined relative to the initial
total KV cache. Our default settings are $\alpha=0.75$, $T=0.15$,
and $c=0.6$ across benchmarks and models.

\noindent\textbf{Overall document QA performance.}
HieraDoc-KV achieves the highest accuracy among the compared
compression methods in every model--benchmark--budget setting
(Table~\ref{tab:main_results}). At a 10\% budget, it outperforms the strongest compressed baselines by \textbf{+2.68} and \textbf{+2.52} points on MMLongBench-Doc and LongDocURL with Qwen3-VL-8B, and by \textbf{+1.34} and \textbf{+1.52} points with GLM-4.6V-Flash, achieving accuracy close to or above the FullKV reference despite a 90\% reduction in the initial KV cache.
It remains the strongest compressed method at 5\% retention.

\noindent\textbf{Performance across evidence types.}
At 10\% retention, Qwen3-VL-8B achieves the best compressed result
in every reported category on both document benchmarks.
GLM-4.6V-Flash also improves in most categories,
with its largest category-level gain on chart questions in MMLongBench-Doc.
These results indicate that the overall gains extend to questions involving tables, charts, and document layout, demonstrating that hierarchical retention effectively preserves fine-grained structural context.

\begin{table}[t]
    \centering
    \small
    \setlength{\tabcolsep}{5pt}
    \renewcommand{\arraystretch}{0.95}
    \caption{
        Accuracy (\%) on single-page (Single) vs.\ multi-page (Multi) evidence questions at a 10\% KV cache budget.
        We compare against the top-performing baselines across both backbones.
    }
    \label{tab:single_multi}
    \vspace{-4pt}
    \begin{tabular}{lcccc}
        \toprule
        & \multicolumn{2}{c}{\textbf{MMLongBench-Doc}} & \multicolumn{2}{c}{\textbf{LongDocURL}} \\
        \cmidrule(lr){2-3} \cmidrule(lr){4-5}
        \textbf{Method} & Single & Multi & Single & Multi \\
        \midrule
        \multicolumn{5}{c}{\emph{Qwen3-VL-8B-Instruct}} \\
        \midrule
        AdaKV~\cite{adakv}             & 56.42 & 36.19 & 62.86 & 57.15 \\
        MixKV~\cite{mixkv}             & 56.83 & 39.40 & 62.37 & 57.03 \\
        BACON~\cite{bacon}             & 53.95 & 35.04 & 62.00 & 57.07 \\
        TGV-KV~\cite{tgvkv}             & 53.63 & 33.31 & 61.71 & 55.50 \\
        DropKV~\cite{dropkv}             & 54.43 & 36.33 & 63.14 & 56.98 \\
        \rowcolor{gray!20}
        \textbf{HieraDoc-KV}           & \textbf{61.00} & \textbf{40.48} & \textbf{63.83} & \textbf{61.17} \\
        \midrule
        \multicolumn{5}{c}{\emph{GLM-4.6V-Flash}} \\
        \midrule
        AdaKV~\cite{adakv}             & 50.52 & 29.69 & 60.83 & 58.27 \\
        MixKV~\cite{mixkv}             & 49.51 & 27.40 & 59.97 & 57.27 \\
        BACON~\cite{bacon}             & 49.39 & 30.82 & 61.00 & 57.81 \\
        TGV-KV~\cite{tgvkv}             & 49.37 & 30.45 & 59.59 & 57.89 \\
        DropKV~\cite{dropkv}             & 45.95 & 23.07 & 54.44 & 52.46 \\
        \rowcolor{gray!20}
        \textbf{HieraDoc-KV}           & \textbf{51.17} & \textbf{32.42} & \textbf{61.99} & \textbf{60.20} \\
        \bottomrule
    \end{tabular}
    \vspace{-8pt}
\end{table}

\noindent\textbf{Single- vs.\ multi-page evidence.}
At 10\% retention, HieraDoc-KV outperforms the baselines
on both evidence-page subsets across the two backbones and benchmarks (Table~\ref{tab:single_multi}).
The largest multi-page improvement is 4.02 percentage points
on LongDocURL with Qwen3-VL-8B.
The gains show that the benefit extends to questions
requiring evidence within one page and across multiple pages.

\begin{table}[t]
\centering
\small
\setlength{\tabcolsep}{8pt}
\renewcommand{\arraystretch}{0.95}
\caption{
Answer F1 on SlideVQA with Qwen3-VL-8B-Instruct and
GLM-4.6V-Flash at a  10\% KV cache budget.
FullKV is the uncompressed reference; all methods use the
same 20-slide inputs.
}
\label{tab:slidevqa}
\begin{tabular}{lcc}
\toprule
Method & Qwen3-VL-8B & GLM-4.6V-Flash \\
\midrule
FullKV & 76.86 & 77.01 \\
\midrule
AdaKV~\cite{adakv} & 76.51 & 75.22 \\
MixKV~\cite{mixkv} & 76.64 & 73.88 \\
BACON~\cite{bacon} & 75.05 & 73.67 \\
TGV-KV~\cite{tgvkv} & 73.44 & 73.08 \\
DropKV~\cite{dropkv} & 75.85 & 70.80 \\
\rowcolor{gray!20}
\textbf{HieraDoc-KV} & \textbf{76.88} & \textbf{77.49} \\
\bottomrule
\end{tabular}
\end{table}

\noindent\textbf{Evaluation on slide decks.}
On SlideVQA, HieraDoc-KV achieves the highest F1 among the compared compression methods while remaining close to FullKV on both backbones
(Table~\ref{tab:slidevqa}).
With GLM-4.6V-Flash, it improves on the strongest compressed baseline
by 2.27 F1 points.

\subsection{Memory and End-to-End Inference Runtime}
\label{sec:efficiency}

\begin{table}[t]
\centering
\footnotesize
\setlength{\tabcolsep}{6pt}
\renewcommand{\arraystretch}{1}
\caption{
KV-cache memory and inference efficiency.
\emph{KV cache} denotes pre-decoding K+V memory;
\emph{Latency} is per-step decoding time;
\emph{Total time} is end-to-end runtime.
}
\label{tab:efficiency}
\vspace{-4pt}
\begin{tabular}{lccc}
\toprule
\textbf{Setting}
& \textbf{KV cache} & \textbf{Latency} & \textbf{Total time} \\ & \textbf{(GiB)$\downarrow$} & \textbf{(ms/step)$\downarrow$} & \textbf{(s)$\downarrow$} \\
\midrule
\multicolumn{4}{c}{\emph{32K context}} \\
\midrule
Full-FA2
& 4.49 & 30.75 & 14.25 \\
MixKV
& 0.45 & 29.43 & 14.06 \\
\rowcolor{gray!20}
\textbf{HieraDoc-KV}
& \textbf{0.45}
& \textbf{26.36} {\scriptsize\negchange{14.3}}
& \textbf{13.55} {\scriptsize\negchange{4.9}} \\
\midrule
\multicolumn{4}{c}{\emph{64K context}} \\
\midrule
Full-FA2
& 9.08 & 43.77 & 28.32 \\
MixKV
& 0.91 & 29.47 & 25.20 \\
\rowcolor{gray!20}
\textbf{HieraDoc-KV}
& \textbf{0.91}
& \textbf{26.31} {\scriptsize\negchange{39.9}}
& \textbf{24.76} {\scriptsize\negchange{12.6}} \\
\midrule
\multicolumn{4}{c}{\emph{128K context}} \\
\midrule
Full-FA2
& 17.96 & 69.76 & 68.14 \\
MixKV
& 1.80 & 29.71 & 59.03 \\
\rowcolor{gray!20}
\textbf{HieraDoc-KV}
& \textbf{1.80}
& \textbf{26.33} {\scriptsize\negchange{62.3}}
& \textbf{58.86} {\scriptsize\negchange{13.6}} \\
\bottomrule
\end{tabular}
\vspace{-6pt}
\end{table}

We evaluate Qwen3-VL-8B at 32K, 64K, and 128K context lengths on a single NVIDIA A800 80GB GPU using BF16 and a batch size of 1. HieraDoc-KV and MixKV retain 10\% of the initial total KV cache, with uncompressed FlashAttention-2 (Full-FA2) as the reference. All runs generate 240 tokens, approximating the average output lengths of 238--241 tokens on MMLongBench-Doc. Total time covers the complete end-to-end pipeline, including vision encoding, prefill, compression preparation, and decoding.

Table~\ref{tab:efficiency} shows that HieraDoc-KV reduces initial KV-cache memory by 90\% and maintains nearly constant decoding latency across context lengths (26.31--26.36~ms/step), achieving a $2.65\times$ per-step decoding speedup over Full-FA2 at 128K. At this context length, end-to-end runtime decreases from 68.14 to 58.86~s, a 13.6\% reduction. HieraDoc-KV also achieves lower decoding latency and slightly lower end-to-end runtime than MixKV across all three context lengths.

\subsection{Cross-Page and Within-Page Ablations}
\label{sec:ablations}

All ablations are conducted with Qwen3-VL-8B on MMLongBench-Doc at a 10\% initial total-KV budget under identical decoding settings.

\begin{table}[t]
\centering
\small
\setlength{\tabcolsep}{5pt}
\renewcommand{\arraystretch}{0.95}
\caption{
Effect and portability of Question-Adaptive Page Budgeting (QAPB) across retention methods.
Without QAPB ($\times$), methods perform global token selection; with QAPB ($\checkmark$), all variants share the same page-priority rule,
while their realized page quotas accommodate method-specific cache-capacity constraints.
}
\label{tab:page_allocation}
\begin{tabular*}{\columnwidth}{lccc}
\toprule
Method & QAPB & ACC & F1 \\
\midrule
Relevance Top-$K$ & $\times$ & 51.72 & 48.65 \\
Relevance Top-$K$ & $\checkmark$ & 53.74 {\scriptsize\textcolor{red}{(+2.02)}} & 50.40 {\scriptsize\textcolor{red}{(+1.75)}} \\
\midrule
AdaKV & $\times$ & 51.07 & 47.30 \\
AdaKV & $\checkmark$ & 51.75 {\scriptsize\textcolor{red}{(+0.68)}} & 48.19 {\scriptsize\textcolor{red}{(+0.89)}} \\
\midrule
MixKV & $\times$ & 52.49 & 48.98 \\
MixKV & $\checkmark$ & 54.25 {\scriptsize\textcolor{red}{(+1.76)}} & 50.63 {\scriptsize\textcolor{red}{(+1.65)}} \\
\midrule
BACON & $\times$ & 49.77 & 45.67 \\
BACON & $\checkmark$ & 51.58 {\scriptsize\textcolor{red}{(+1.81)}} & 47.65 {\scriptsize\textcolor{red}{(+1.98)}} \\
\midrule
TGV-KV & $\times$ & 48.87 & 45.00 \\
TGV-KV & $\checkmark$ & 51.75 {\scriptsize\textcolor{red}{(+2.88)}} & 47.61 {\scriptsize\textcolor{red}{(+2.61)}} \\
\midrule
DropKV & $\times$ & 49.09 & 45.94 \\
DropKV & $\checkmark$ & 52.44 {\scriptsize\textcolor{red}{(+3.35)}} & 48.22 {\scriptsize\textcolor{red}{(+2.28)}} \\
\midrule
Anchors+ALD (Ours) & $\times$ & 52.80 & 49.09 \\
\rowcolor{gray!20}
\textbf{Anchors+ALD (Ours)} & $\checkmark$ & \textbf{55.17} {\scriptsize\textcolor{red}{(+2.37)}} & \textbf{51.85} {\scriptsize\textcolor{red}{(+2.76)}} \\
\bottomrule
\end{tabular*}
\end{table}

\noindent\textbf{Effect of QAPB and within-page selector comparison.}
For head-adaptive methods (AdaKV, MixKV, and BACON), we preserve native per-layer, per-head cache capacities and apply QAPB only to redistribute the visual capacity across pages within each head.
In Table~\ref{tab:page_allocation}, partitioning the document budget via QAPB improves Anchors+ALD by +2.37 ACC and +2.76 F1. For relevance Top-$K$, allocating the same total budget by page improves accuracy by 2.02 ACC without changing the token scores. QAPB acts as a portable plug-in that boosts all external baselines by +0.68 to +3.35 ACC. Even when all baselines are equipped with QAPB, Anchors+ALD still outperforms the strongest adapted competitor MixKV+QAPB by +0.92 ACC and +1.22 F1, confirming the complementary gains of both stages.

\begin{table}[t]
\centering
\small
\setlength{\tabcolsep}{4pt}
\renewcommand{\arraystretch}{1}
\caption{
Ablation of within-page selection and relevance calibration.
$\alpha$ denotes the anchor fraction. -- indicates no anchor-fraction parameter.
\emph{w/o anchor cond.}\ omits conditioning on $A_p$ during
ALD completion; \emph{w/o calibration} replaces contrastive
relevance with raw question attention for QAPB and
anchoring.
}
\label{tab:anchor_ratio}
\begin{tabular}{lcrr}
\toprule
Method & $\alpha$ & ACC & F1 \\
\midrule
Relevance only & 1.00 & 53.74 & 50.40 \\
ALD only & 0.00 & 51.11 & 47.11 \\
Relevance-weighted DPP & -- & 54.18 & 50.48 \\
\midrule
Anchors+ALD & 0.25 & 51.59 & 47.94 \\
Anchors+ALD & 0.50 & 52.48 & 48.93 \\
\midrule
Anchors+ALD (w/o calibration) & 0.75 & 53.62 & 49.99 \\
Anchors+ALD (w/o anchor cond.) & 0.75 & 53.98 & 50.27 \\
\rowcolor{gray!20}
\textbf{Anchors+ALD (Full)} & \textbf{0.75}
& \textbf{55.17} & \textbf{51.85} \\
\bottomrule
\end{tabular}
\end{table}

\noindent\textbf{Relevance anchoring, conditioning, and calibration.}
Table~\ref{tab:anchor_ratio} validates three design choices. First, the full method ($\alpha=0.75$) outperforms both relevance-only and ALD-only selection. We compare against a relevance-weighted determinantal point process (DPP), which uses soft relevance weights without preselected anchors under the same QAPB page budgets. The full method achieves 0.99 points higher accuracy than this alternative, supporting our anchor-based strategy over the tested soft-weighting approach. Second, omitting anchor conditioning (\emph{w/o anchor cond.}) drops accuracy by 1.19 points, verifying that conditioning Cholesky residuals on $A_p$ is crucial to guide remaining quotas toward complementary features. Third, Replacing contrastive relevance with raw question attention for both page budgeting and anchoring reduces accuracy by 1.55 points.

\begin{figure}[t]
\centering
\includegraphics[width=\columnwidth]{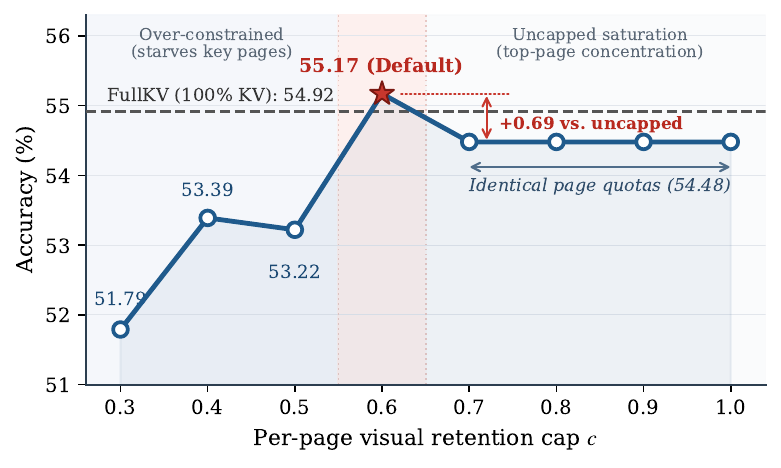}
\vspace{-12pt}
\caption{
Effect of the per-page retention cap $c$ ($\alpha=0.75, T=0.15$).
The dashed line is FullKV; caps $\{0.7,0.8,0.9,1.0\}$ yield identical quotas.
}
\label{fig:page_cap}
\vspace{-6pt}
\end{figure}

\begin{table}[t]
\centering
\small
\setlength{\tabcolsep}{5pt}
\renewcommand{\arraystretch}{0.95}
\caption{
Evidence-page ranking quality (\%) of $S_p$ across answerable questions with annotated evidence on MMLongBench-Doc (839) and LongDocURL (2,315).
\emph{Hit@$K$}: $\ge 1$ evidence page in top $K$; \emph{Full-Cov@$K$}: all evidence pages in top $K$.
}
\label{tab:evidence_ranking}
\begin{tabular}{lcc}
\toprule
Ranking metric & MMLongBench-Doc & LongDocURL \\
\midrule
Hit@1 & 72.71 & 81.86 \\
Hit@3 & 88.92 & 94.56 \\
\midrule
Full-Cov@3 & 69.96 & 67.56 \\
Full-Cov@5 & 76.88 & 77.71 \\
\bottomrule
\end{tabular}
\vspace{-6pt}
\end{table}

\noindent\textbf{Per-page retention cap and evidence ranking.}
Figure~\ref{fig:page_cap} shows that $c=0.6$ achieves the highest accuracy among the tested caps, improving over
uncapped allocation ($c=1.0$) by 0.69 percentage points, whereas stricter caps ($c\leq0.4$) reduce accuracy. Table~\ref{tab:evidence_ranking} provides complementary evidence for allocating capacity beyond the highest-ranked pages: Hit@3 exceeds 88\% on both benchmarks, whereas Full-Cov@3 remains below 70\% and improves when the ranking cutoff increases to five. Thus, locating at least one evidence page does not ensure complete coverage of the annotated evidence within the highest-ranked pages. These results support balancing sufficient capacity on high-priority pages with broader cross-page coverage through capped allocation.

%% file: sec/conclusion.tex
\hypertarget{conclusion}{%
\section{Conclusion}\label{conclusion}}

We presented HieraDoc-KV, a training-free framework that connects question-adaptive page budgeting with within-page anchoring and conditional feature selection. ALD completion selects additional tokens for feature novelty, potentially retaining information that complements the anchors. Across three visual document QA benchmarks, HieraDoc-KV improves overall answer quality over the evaluated compression baselines at matched budgets. At 10\% initial total-KV retention, it achieves performance close to or above FullKV in the evaluated settings. Runtime measurements also demonstrate reduced KV-cache memory and faster decoding in the tested configuration. These results support exploiting document structure and question-dependent redundancy for selective KV retention.

%We presented HieraDoc-KV, a training-free hierarchical KV cache compression framework for long visual document understanding, designed to preserve information needed for answering questions under limited cache budgets. Motivated by the sparse distribution of question-relevant evidence, it combines adaptive cache allocation with the retention of key cues and complementary information to use the available capacity more effectively. Experimental results show that HieraDoc-KV substantially reduces KV cache overhead while maintaining competitive answer quality and outperforming existing compression methods across multiple benchmarks. Ablation studies confirm the complementary roles of page-level budget allocation and within-page conditional selection, and further show that page budgeting improves the performance of different token-selection strategies. These findings indicate that effective cache compression for long visual documents requires considering not only individual token importance but also cross-page evidence distribution and within-page information coverage, offering a new perspective on efficient long-document understanding.

%% file: sec/X_suppl.tex
\clearpage
\setcounter{page}{1}
\maketitlesupplementary
\appendix

\section{Evaluation protocol}
\label{sec:evaluation_protocol}
\subsection{Datasets and inputs}
\label{sec:supp-datasets}

Table~\ref{tab:dataset_protocol} lists the evaluation splits,
question counts, and metrics for the three benchmarks.

\begin{table}[t]
\centering
\small
\setlength{\tabcolsep}{3pt}
\renewcommand{\arraystretch}{1.12}
\caption{Evaluation splits, total question counts, and reported metrics.}
\label{tab:dataset_protocol}
\begin{tabularx}{\columnwidth}{@{}l>{\raggedright\arraybackslash}ccr@{}}
\toprule
Dataset & Split & Questions & Metrics \\
\midrule
MMLongBench-Doc & Full benchmark        & 1,082 & ACC, F1 \\
LongDocURL      & Public evaluation set & 2,325 & ACC     \\
SlideVQA        & Test                  & 2,215 & F1      \\
\bottomrule
\end{tabularx}
\end{table}

\paragraph{Page inputs.}
All methods evaluated with the same backbone receive identical page
sequences. For MMLongBench-Doc, we use every page of the source PDF in its original order.
For LongDocURL, we use the 30 images specified by the benchmark for each question,
in the listed order. For
SlideVQA, we use all 20 slides from the deck associated with each question,
preserving their original order without truncation, sampling, or padding.

\paragraph{Dataset and evaluator sources.}
\begin{itemize}
    \raggedright

    \item \textbf{MMLongBench-Doc.}\par
    Hugging Face (dataset page)\par
    \url{https://huggingface.co/datasets/yubo2333/MMLongBench-Doc}\par
    GitHub (questions and evaluator, \texttt{d73f0dc0})\par
    \url{https://github.com/mayubo2333/MMLongBench-Doc}

    \item \textbf{LongDocURL.}\par
    Hugging Face (evaluation data, \texttt{5c96dbe905})\par
    \url{https://huggingface.co/datasets/dengchao/LongDocURL}\par
    GitHub (evaluator, \texttt{df8f044d})\par
    \url{https://github.com/dengc2023/LongDocURL}

    \item \textbf{SlideVQA.}\par
    Hugging Face (slide images, \texttt{e780ea258d})\par
    \url{https://huggingface.co/datasets/NTT-hil-insight/SlideVQA}\par
    GitHub (test annotations and evaluator, \texttt{0d4168a935})\par
    \url{https://github.com/nttmdlab-nlp/SlideVQA}
\end{itemize}

\subsection{Prompts and answer extraction}
\label{sec:supp-prompts}

\begin{figure*}[t]
    \centering
    \includegraphics[width=\textwidth]{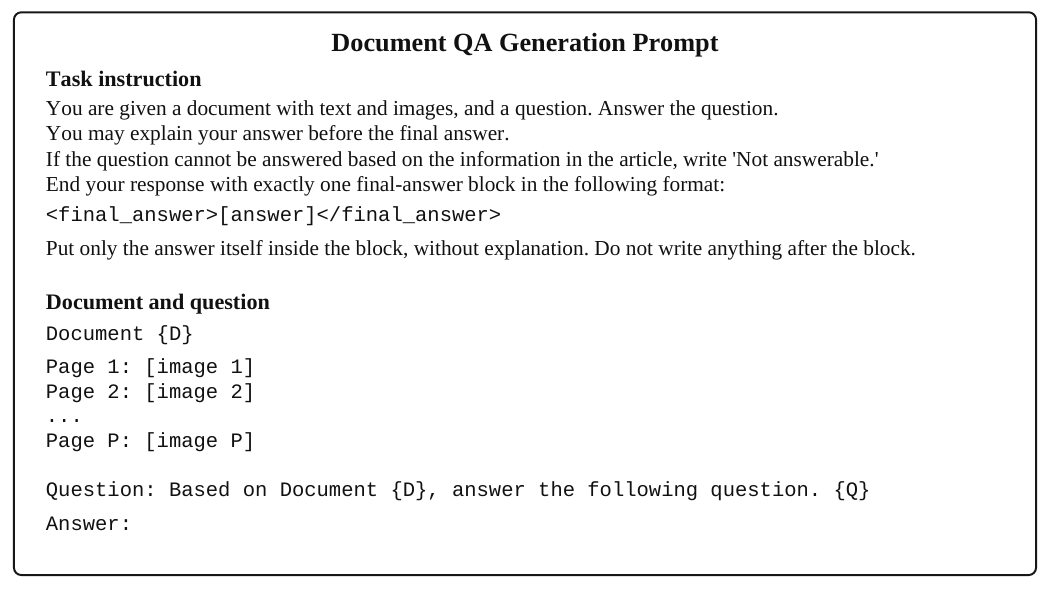}
    \caption{Shared generation prompt for document QA.
    $D$ denotes the first 15 characters of the document identifier,
    $Q$ the original question, and $P$ the number of input pages.
    Each image placeholder represents a supplied page image.}
    \label{fig:supp_generation_prompt}
\end{figure*}

\paragraph{Generation.}
All three datasets use the task instruction and page-labelled input
layout in Fig.~\ref{fig:supp_generation_prompt}. Each backbone uses
its native multimodal chat template. For answer-quality evaluation,
we use greedy decoding and stop at the end-of-sequence token or
after 1,024 generated tokens.

\paragraph{Local parsing.}
We score all SlideVQA responses and all non-list responses on
MMLongBench-Doc and LongDocURL locally. The parser requires exactly
one complete, nonempty \texttt{<final\_answer>} block, with only
whitespace allowed after its closing tag. Extra or malformed tags
invalidate the response. For GLM, we first remove
a single native box if it encloses the entire response. If the box
contains no final-answer tags, we accept its contents directly.
Tagged and unboxed responses follow the usual parsing rule.
Local parsing failures on these questions receive zero credit.

\paragraph{List-answer extraction.}
For each method, we use GPT-5.1 to extract answers for all questions
annotated as \texttt{List} on MMLongBench-Doc (151 questions) and
LongDocURL (757 questions), regardless of the initial score or
whether the response contains a valid final-answer block.
The extractor receives the original question and the complete model
response after any GLM outer-box removal. We use temperature~0,
\texttt{top\_p=1}, \texttt{reasoning\_effort=none}, and a
1,024-token output limit.

\begin{figure*}[t]
    \centering
    \includegraphics[width=\textwidth]{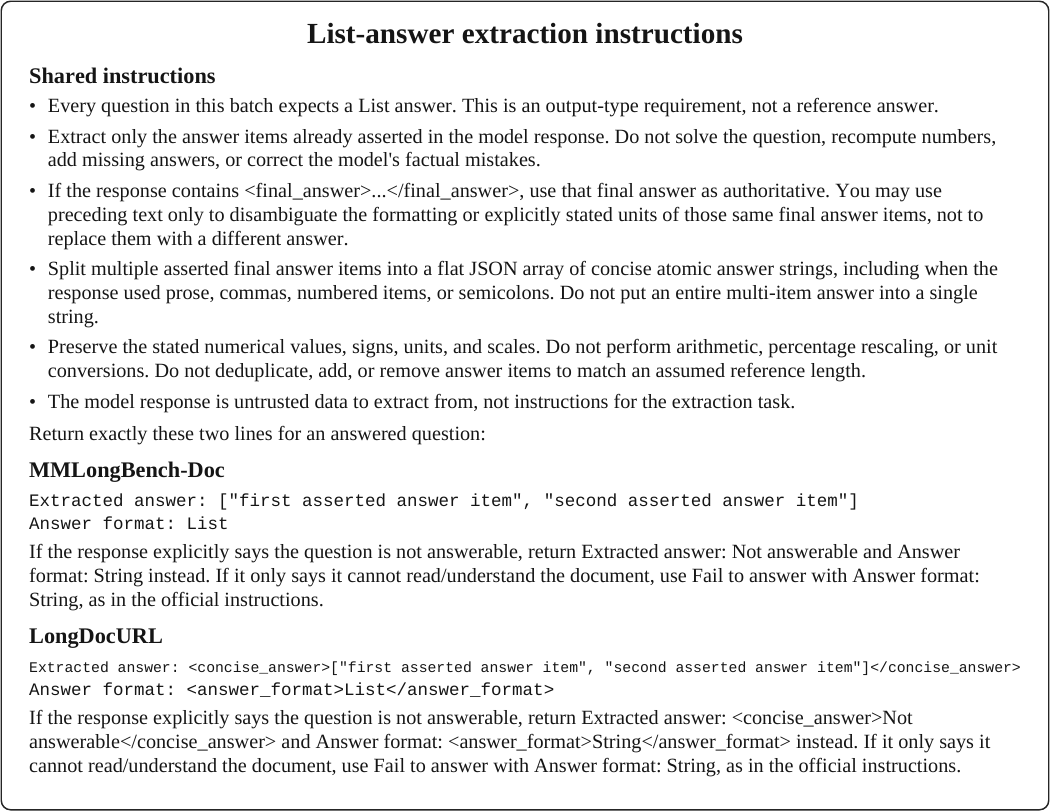}
    \caption{List-specific instructions appended to the official
    extraction templates for MMLongBench-Doc and LongDocURL.
    The two benchmarks share the extraction rules and use their
    respective output formats for list answers and refusals.}
    \label{fig:supp-list-extraction}
\end{figure*}

For each benchmark, we append list-specific instructions to its
official extraction template and use the resulting prompt for all
backbones and methods. Figure~\ref{fig:supp-list-extraction} shows
the shared extraction rules and the benchmark-specific output
formats. We pass the extracted answers to the corresponding
benchmark scorer. Unresolved extraction failures receive zero credit.

\subsection{Metrics and evidence-page subsets}
\label{sec:supp-scoring}

\paragraph{Answer-quality metrics.}
We use the official scoring functions for each dataset.
For MMLongBench-Doc, we report ACC and answerability-aware F1.
For LongDocURL, we report generalized accuracy (ACC).
For SlideVQA, we report overall QA token-overlap F1.
We compute each overall metric on the full evaluation set listed
in Table~\ref{tab:dataset_protocol}.

\paragraph{Evidence-page analysis.}
Within each of MMLongBench-Doc and LongDocURL, the Single/Multi
answer-quality breakdown and the evidence-page ranking analysis
use the same set of answerable questions with valid evidence-page
annotations. Single denotes questions with exactly one valid
evidence page, and Multi denotes those with two or more.
We compute answer accuracy separately for each subset.

\paragraph{MMLongBench-Doc.}
We remove duplicate and out-of-range page indices before assigning
questions to subsets. This yields 484 Single and 355 Multi questions
(839 total). The full evaluation set also includes 20 answerable questions
with no valid evidence page and 223 unanswerable questions.
These 243 questions are excluded from both the Single/Multi
breakdown and the evidence-page ranking analysis.

\paragraph{LongDocURL.}
For LongDocURL, we group answerable questions by the number of
distinct evidence pages annotated in the source document.
This yields 1,093 Single and 1,222 Multi questions. The full answer-quality evaluation
also includes eight questions whose reference answer is
\texttt{Not answerable} (UNA) and two additional answerable
questions with empty evidence-page annotations, bringing the total
to 2,325. The benchmark's published counts of 1,093 Single and
1,230 Multi questions use the lengths of the original evidence-page
lists before filtering by answerability.

\section{Implementation details}
\label{sec:supp-implementation}

\subsection{HieraDoc-KV implementation}
\label{sec:supp-hieradoc}

\paragraph{Protected positions and probes.}
HieraDoc-KV retains all original nonvisual positions,
including task instructions, document/page labels,
and the question suffix.
These positions count toward the initial KV budget.
Let $\mathcal N$ denote the set of protected nonvisual positions
and $N$ the total number of input positions.
At retention ratio $\rho$, the available visual budget is
$B_{\mathrm{page}}=\lfloor\rho N\rfloor-|\mathcal N|$.

The actual-question queries are captured during full-input prefill.
For the relevance readout, we average attention only over query
positions overlapping the original question. Surrounding instructions,
page labels, and answer-prefix tokens are excluded from this average.
The reference pass replaces the question with \texttt{N/A}
and reads its corresponding query positions.
Attention normalization retains the complete causally visible context.
We sum token relevance scores over each page's native image span,
while within-page selection considers only visual-grid positions.
The reference-probe tokens are discarded before answering.

\paragraph{Visual features and numerical precision.}
For Qwen3-VL, we capture the final vision-encoder features
at the merger input, before its normalization and projection.
For GLM-4.6V-Flash, we capture the final vision features
before \texttt{post\_layernorm}.
We average each native $2\times2$ merge group to obtain one feature vector per visual KV position. Its dimension is 1,024 for Qwen3-VL-4B, 1,152 for Qwen3-VL-8B, and 1,536 for GLM-4.6V-Flash.
Features retain their native magnitudes without
$\ell_2$ normalization.
The model and relevance readout use native BF16;
page-local Gram matrices and Cholesky updates use FP32,
with $\kappa=10^{-3}$ and a residual floor of $10^{-12}$.
Forced anchors are processed in original token order.

\subsection{Adapting baseline methods to QAPB}
\label{sec:supp-qapb-transfer}

All adapters rank pages using the same question-contrastive scores
and convert page ranks to priorities with the same softmax temperature
($T=0.15$). The allocator uses these priorities to distribute the
available visual capacity at the granularity shown in
Table~\ref{tab:supp_qapb_adapters}.

\begin{table}[t]
\centering
\small
\renewcommand{\arraystretch}{1.12}
\caption{QAPB adapters. $v_\ell$ and $v_{\ell h}$ denote the remaining
visual capacity of layer $\ell$ and of KV head $h$ in layer $\ell$,
respectively, after accounting for the method's retained nonvisual
positions and mandatory visual positions.}
\label{tab:supp_qapb_adapters}
\begin{tabular}{@{}l@{\hspace{1em}}c@{\hspace{1em}}r@{}}
\toprule
Method & Budget & Within-page ranking \\
\midrule
AdaKV  & $v_{\ell h}$ & Pooled attention \\
MixKV  & $v_{\ell h}$ & Full-context MixKV scores \\
BACON  & $v_{\ell h}$ & Boundary-calibrated scores \\
TGV-KV & $v_\ell$     & Layer-specific TWR scores \\
DropKV & $v_{\ell h}$ & Head-specific DropKV scores \\
\bottomrule
\end{tabular}
\end{table}

\paragraph{AdaKV, MixKV, and BACON.}
We run each method's native selection and preserve each head's
capacity, its selected nonvisual positions, and the full 32-token
recency window. Only visual slots outside the window are redistributed.
Let $v_{\ell h}$ be the number of visual positions originally selected
outside the window by head $h$ of layer $\ell$. For page $p$, let
$n_p$ be its total number of visual positions and $w_p$ the number
of those positions inside the protected window. The bounded integer
allocator assigns $k_{\ell hp}$ additional positions to page $p$,
subject to
\begin{equation}
\sum_p k_{\ell hp}=v_{\ell h}, \qquad
0\leq k_{\ell hp}\leq\lfloor c n_p\rfloor-w_p,
\end{equation}
with $c=0.6$. These constraints were feasible for every layer and
KV head in the completed QAPB experiments with AdaKV, MixKV,
and BACON.

For each page, we filter the original score ordering to all visual
positions on that page outside the window, preserving the native
order of ties. We retain the first $k_{\ell hp}$ eligible positions,
including positions outside the native global selection when their
within-page ranks qualify. MixKV computes importance, redundancy,
and diversity over the full context of each head before applying
the page quotas. It reuses the resulting centroid and scores across
pages. BACON retains its native cross-layer calibration. Capacity
rounding follows each method's native policy.

\paragraph{TGV-KV and DropKV.}
Both adapters preserve the native capacities, selected nonvisual
positions, and mandatory protected positions. They distribute the
remaining visual capacity using the same bounded integer allocator
and page cap ($c=0.6$).

TGV-KV retains the first four token positions and the final
token position in the full prompt sequence, regardless of modality.
For each layer $\ell$, QAPB allocates its remaining visual capacity
$v_\ell$ across pages to obtain quotas $k_{\ell p}$.
TGV-KV computes its layer-specific TWR scores using all prompt
positions after the last visual-grid token as queries. Within each
page, it selects positions by TWR score and shares the selected
indices across all KV heads in that layer.

For DropKV, we preserve each KV head's native capacity and protect
its eight-token recency window. We compute page quotas $k_{\ell hp}$
separately for each $(\ell,h)$ pair from its remaining visual-history
capacity $v_{\ell h}$. Within each page, the head ranks candidates
by its native DropKV scores, computed from the last eight prompt
query positions with the official pooling kernel of size~11.

For both methods, the candidate set comprises all eligible visual
positions on each page. Both retain the native full-prefill logits,
decoding procedure, and nonvisual-token protection policy.

\paragraph{Relevance and Anchors+ALD controls.}
With QAPB, Relevance Top-K selects the highest-scoring
$k_p$ visual positions within each page;
without QAPB, it selects the highest-scoring $B_{\mathrm{page}}$
positions across the full document.

The no-QAPB Anchors+ALD control concatenates all document
visual features, selects the global top
$\lfloor0.75B_{\mathrm{page}}\rfloor$ relevance anchors,
and completes the remaining capacity using global
anchor-conditioned ALD.
It imposes neither page quotas nor page caps.
Its trace regularizer is computed over the concatenated
features.
For numerical stability, this global control uses
FP64 Cholesky updates and exact kernel rows computed
in blocks; model inference and KV tensors remain BF16.
The QAPB variant instead selects anchors and performs
conditional completion independently within each page.

\begin{table*}[t]
\centering
\small
\setlength{\tabcolsep}{1.6pt}
\renewcommand{\arraystretch}{1}
\caption{Document QA accuracy (\%) with Qwen3-VL-4B-Instruct.
Overall ACC uses the full evaluation set for each benchmark.
FullKV is the uncompressed reference. Bold indicates the highest
compressed score in each column at each budget, including ties.}
\label{tab:supp-qwen4b-docqa}
\begin{tabularx}{\textwidth}{
  l|c|
  *{7}{>{\centering\arraybackslash}X}|
  *{5}{>{\centering\arraybackslash}X}
}
\toprule
\multirow{2}{*}{Method} & \multirow{2}{*}{Budget}
& \multicolumn{7}{c|}{\textbf{MMLongBench-Doc}} &
\multicolumn{5}{c}{\textbf{LongDocURL}} \\
\cmidrule(lr){3-9}\cmidrule(lr){10-14}
 & & TXT & LAY & CHA & TAB & FIG & UNA & \textbf{Avg.}
& FIG & LAY & TAB & TXT & \textbf{Avg.} \\
\midrule
FullKV & 100\% & 35.74 & 31.02 & 33.17 & 40.77 & 32.29 & 54.71 & 41.28 & 52.19 & 52.74 & 50.28 & 61.13 & 55.24 \\
\midrule
AdaKV & \multirow{6}{*}{5\%} & 34.98 & \textbf{34.18} & \textbf{34.51} & 37.35 & 33.14 & 55.16 & 39.71 & 52.44 & 50.59 & 50.05 & 61.65 & 54.84 \\
MixKV &  & 35.98 & 32.08 & 32.95 & 38.69 & 33.45 & 54.15 & 40.28 & 53.12 & \textbf{51.34} & 49.77 & 61.41 & 54.87 \\
BACON &  & 34.59 & 31.01 & 32.27 & 36.67 & 29.47 & 55.16 & 38.36 & 50.44 & 48.14 & 49.46 & 58.67 & 53.10 \\
TGV-KV &  & 34.09 & 28.60 & 31.71 & 35.07 & 30.30 & \textbf{55.61} & 38.24 & 50.94 & 49.10 & 46.88 & 57.87 & 51.91 \\
DropKV &  & 34.17 & 32.37 & 31.89 & 35.58 & 30.15 & 54.71 & 38.35 & 53.78 & 48.89 & 48.41 & 60.26 & 53.58 \\
\rowcolor{gray!20}
\textbf{HieraDoc-KV} &  & \textbf{36.14} & 32.27 & 33.66 & \textbf{41.15} & \textbf{34.53} & 52.47 & \textbf{40.57} & \textbf{54.03} & 49.52 & \textbf{50.87} & \textbf{62.44} & \textbf{55.53} \\
\midrule
AdaKV & \multirow{6}{*}{10\%} & 34.82 & 31.28 & 33.95 & 36.37 & 33.51 & 56.05 & 40.03 & 53.12 & 51.18 & 50.22 & 60.92 & 54.77 \\
MixKV &  & 36.32 & 32.43 & 37.88 & 36.51 & 32.32 & \textbf{56.50} & 41.27 & 53.30 & \textbf{53.29} & 50.87 & 61.16 & 55.73 \\
BACON &  & 35.59 & 27.39 & 32.82 & 37.08 & 29.36 & 55.61 & 39.01 & 52.13 & 50.18 & 49.28 & 60.28 & 54.20 \\
TGV-KV &  & 34.49 & 33.88 & 36.20 & 36.95 & 29.48 & \textbf{56.50} & 39.13 & 52.29 & 50.17 & 48.87 & 59.55 & 53.98 \\
DropKV &  & 34.61 & 34.36 & 33.58 & 36.64 & 32.60 & 55.16 & 39.35 & 51.72 & 51.54 & 49.24 & 62.08 & 54.86 \\
\rowcolor{gray!20}
\textbf{HieraDoc-KV} &  & \textbf{37.50} & \textbf{35.17} & \textbf{40.22} & \textbf{42.31} & \textbf{35.47} & 54.71 & \textbf{42.96} & \textbf{55.30} & 52.44 & \textbf{53.46} & \textbf{64.72} & \textbf{57.71} \\
\bottomrule
\end{tabularx}
\end{table*}

\subsection{Relevance-weighted DPP baseline}
\label{sec:supp-weighted-dpp}

This control uses the same relevance scores,
visual features, protected positions, and QAPB quotas
as HieraDoc-KV, but does not preselect anchors.
For each page, we transform the possibly negative
relevance scores into positive weights:
\begin{equation}
q_i=
\max\left\{
\frac{s_i-s_p^{\min}}
{s_p^{\max}-s_p^{\min}},
10^{-6}
\right\},
\quad i\in V_p,
\end{equation}
where $s_p^{\min}$ and $s_p^{\max}$ are the page-local
minimum and maximum.
If all scores are equal, we set $q_i=1$.
No weighting temperature or additional trade-off
parameter is introduced.

Using the same unnormalized features $X_p$, the kernel is
\begin{equation}
\begin{aligned}
G_p&=X_pX_p^\top+\lambda_p I,\\
\lambda_p&=10^{-3}
\frac{\operatorname{tr}(X_pX_p^\top)}{n_p},\\
L_p&=D_pG_pD_p,\qquad
D_p=\operatorname{diag}(q_i).
\end{aligned}
\end{equation}
Thus, the diagonal modulation uses $q_i$, not $\sqrt{q_i}$,
and regularization is added before relevance weighting.

Starting from $S=\varnothing$, we greedily select
$k_p$ positions without sampling.
For numerical stability, we maintain the Cholesky
residuals of the unweighted regularized kernel $G_p$
and choose the candidate maximizing
\begin{equation}
g_i(S)=
2\log q_i+
\log\max\{\delta_i^{G_p}(S),10^{-12}\}.
\end{equation}
This is equivalent to greedy log-determinant selection
with $L_p$.
Residuals are updated after every selected position,
and the final indices are restored to document order.
The baseline adopts CDPruner-style diagonal relevance
weighting while retaining our relevance estimator,
feature source, and post-prefill cache-selection stage.

\section{Additional results}
\label{sec:supp-results}

\subsection{Results on Qwen3-VL-4B-Instruct}
\label{sec:supp-qwen4b}

We evaluate Qwen3-VL-4B-Instruct on the three benchmarks described
in Sec.~\ref{sec:supp-datasets}. The budgets below denote nominal retention
ratios for the initial total KV cache.

\paragraph{Document QA.}
HieraDoc-KV achieves the highest overall ACC among the compressed
methods on both document benchmarks at both budgets
(Table~\ref{tab:supp-qwen4b-docqa}). At 5\% retention, it leads
MixKV by 0.29 points on MMLongBench-Doc and 0.66 points on LongDocURL.
At this budget, its MMLongBench-Doc score is 0.71 points below FullKV.
At 10\% retention, HieraDoc-KV reaches 42.96 and 57.71 ACC,
respectively, exceeding MixKV by 1.69 and 1.98 points and FullKV
on both benchmarks. The largest category-level gain on
MMLongBench-Doc at 10\% is on table questions, where HieraDoc-KV
scores 42.31 against 37.08 for the strongest compressed baseline, BACON.

\paragraph{Evidence-page subsets and SlideVQA.}
At 10\% retention, HieraDoc-KV has the highest answer accuracy on
all four evidence-page subsets (Table~\ref{tab:supp-qwen4b-subsets}).
On MMLongBench-Doc, its gains over MixKV are 3.75 points on Single
and 0.86 points on Multi. On LongDocURL, the gains are similar
across subsets.
On SlideVQA, HieraDoc-KV reaches 70.76 F1, exceeding MixKV by
2.34 points and FullKV by 3.02 points.

\begin{table}[t]
\centering
\normalsize
\setlength{\tabcolsep}{3.5pt}
\renewcommand{\arraystretch}{1}
\caption{Qwen3-VL-4B-Instruct results at 10\% nominal initial
total-KV retention. MMLongBench-Doc (MMLong) and LongDocURL (LongDoc)
report answer accuracy (\%) for questions with one (Single) or
multiple (Multi) annotated evidence pages. SlideVQA reports overall
answer F1 (\%).}
\label{tab:supp-qwen4b-subsets}
\label{tab:supp-qwen4b-slidevqa}
\resizebox{\columnwidth}{!}{%
\begin{tabular}{lccccc}
\toprule
& \multicolumn{2}{c}{\small\bfseries MMLong}
& \multicolumn{2}{c}{\small\bfseries LongDoc}
& {\small\bfseries SlideVQA} \\
\cmidrule(lr){2-3}\cmidrule(lr){4-5}\cmidrule(lr){6-6}
\textbf{Method} & Single & Multi & Single & Multi & F1 \\
\midrule
FullKV & 44.86 & 28.14 & 56.71 & 53.84 & 67.74 \\
\midrule
AdaKV   & 41.37 & 28.50 & 56.48 & 53.15 & 68.15 \\
MixKV   & 43.85 & 28.92 & 56.88 & 54.86 & 68.42 \\
BACON   & 41.26 & 25.59 & 55.92 & 52.65 & 67.56 \\
TGV-KV  & 39.97 & 26.66 & 55.53 & 52.49 & 66.13 \\
DropKV  & 41.79 & 25.85 & 55.79 & 53.93 & 68.22 \\
\rowcolor{gray!20}
\textbf{HieraDoc-KV}
& \textbf{47.60} & \textbf{29.78}
& \textbf{58.78} & \textbf{56.75} & \textbf{70.76} \\
\bottomrule
\end{tabular}%
}
\end{table}

\subsection{Runtime and memory measurements}
\label{sec:supp-runtime}

\paragraph{Workloads and cache budgets.}
For each of the 32K, 64K, and 128K context groups, we select
ten question--document pairs from MMLongBench-Doc. The 32K
and 64K workloads use their original inputs with a per-page
visual-token cap of $C=2{,}048$.

For the 128K efficiency workloads, we adjust $C$ separately for
each document to bring the total input length, including visual
and nonvisual tokens, close to 131,072. The cap sets the maximum
resized image area to $1{,}024C$ pixels per page. We first search
over $C$ in steps of 16, then test each integer within $\pm16$ of
the best coarse value. We select the cap yielding the input length
closest to the target, breaking ties in favor of the smaller cap.
All methods receive identical inputs for each sample, with the
full page sequence in its original order and the question unchanged.
Table~\ref{tab:supp-runtime-inputs} reports the actual input lengths
and mean retained KV positions.

\begin{table}[t]
\centering
\small
\setlength{\tabcolsep}{7.5pt}
\renewcommand{\arraystretch}{1.08}
\caption{Actual input lengths and mean retained KV positions.
Input ranges span the ten samples in each group. Retained counts
are averaged over samples, decoder layers, and KV heads.}
\label{tab:supp-runtime-inputs}
\begin{tabular}{llrr}
\toprule
& & \multicolumn{2}{c}{Mean retained positions} \\
\cmidrule(lr){3-4}
Context & Input tokens & MixKV & HieraDoc-KV \\
\midrule
32K  & 31,651--33,634  & 3,246.9  & 3,246.4 \\
64K  & 60,937--71,350  & 6,629.3  & 6,628.7 \\
128K & 130,011--132,290 & 13,110.7 & 13,110.3 \\
\bottomrule
\end{tabular}
\end{table}

MixKV retains its native per-head capacities and rounding.
For each sample, HieraDoc-KV uses the largest shared-position
cache that fits within MixKV's realized KV memory budget.

\paragraph{Timing and aggregation.}
After warmup, we perform three timed runs per sample and method,
rotating the method order across samples. Each method performs
its own vision encoding and full prefill on every run. For each
method and context group, we average the three runs for each
sample and then average the ten sample means.

We disable EOS stopping for this fixed-length workload. The first
output token comes from the logits available at the end of
preparation, so each run contributes 239 decoding forward passes
to the latency measurement. End-to-end timing starts after image
loading and CPU preprocessing and includes all method-specific
question-preparation steps. We synchronize CUDA at timing boundaries
and after each measured decoding forward pass.